\documentclass[letterpaper]{article} % DO NOT CHANGE THIS
\PassOptionsToPackage{table}{xcolor} % aaai2027.sty loads xcolor; add table option
\usepackage{aaai2027}  % DO NOT CHANGE THIS
\usepackage[hyphens]{url}  % DO NOT CHANGE THIS
\usepackage{graphicx} % DO NOT CHANGE THIS
\usepackage{natbib}  % DO NOT CHANGE THIS AND DO NOT ADD ANY OPTIONS TO IT
\usepackage{caption} % DO NOT CHANGE THIS AND DO NOT ADD ANY OPTIONS TO IT
\usepackage{booktabs}
\usepackage{multirow}
\usepackage{amsmath}
\usepackage{amssymb}
\usepackage{pifont}
\usepackage{makecell}

\definecolor{lightred}{HTML}{f6c6ad}
\definecolor{lightgreen}{HTML}{b4e5a2}
\definecolor{lightblue}{HTML}{a6caec}
\definecolor{deepgreen}{RGB}{0,100,45}

\title{VIC-HTN: Verifiable Intent Compilation\\with LLMs as Untrusted Parsers}
\author{
    Hong Kang\textsuperscript{\rm 1,\rm 4}\thanks{Corresponding author.},
    Eric Wang\textsuperscript{\rm 2},
    Oguzhan Baser\textsuperscript{\rm 3},
    Nico Vergauwen\textsuperscript{\rm 2},
    Sam Kazemian\textsuperscript{\rm 2},\\
    Elahe Sadeghi\textsuperscript{\rm 3},
    Weixu Zhang\textsuperscript{\rm 1,\rm 4},
    Yankai Chen\textsuperscript{\rm 1,\rm 5},
    Xiuying Chen\textsuperscript{\rm 5},
    Xue Liu\textsuperscript{\rm 1,\rm 4,\rm 5}
}
\affiliations{
    \textsuperscript{\rm 1}McGill University\\
    \textsuperscript{\rm 2}Theseus AI Labs\\
    \textsuperscript{\rm 3}The University of Texas at Austin\\
    \textsuperscript{\rm 4}Mila -- Quebec AI Institute\\
    \textsuperscript{\rm 5}Mohamed bin Zayed University of Artificial Intelligence (MBZUAI)\\
    hong.kang@mail.mcgill.ca
}

\begin{document}

\maketitle

\begin{abstract}
Large language model (LLM) agents increasingly turn natural-language requests into real-world actions, where a single hallucinated field can cause irreversible loss.
We study this problem in decentralized finance (DeFi), a high-stakes domain where every transaction can be replayed deterministically.
We introduce VIC-HTN (Verifiable Intent Compilation via Hierarchical Task Networks), a neuro-symbolic compiler that restricts the LLM to an untrusted parser emitting only a typed intent.
A deterministic envelope then completes missing fields, plans hierarchically, and grounds execution-critical parameters from a trusted registry and pinned chain state.
It checks constraints and abstains on ambiguous or infeasible requests.
We also introduce \textsc{Rivet}, a benchmark of 4,300 episodes grounded in real, replay-verified transactions, including 300 mined multi-step composites.
Across nine parsers spanning 4B-effective to 284B parameters, VIC-HTN improves transaction-argument correctness by 9.6--35.1 percentage points over each model's strongest LLM-only baseline.
Deterministic completion fills in or asks for unstated values, and its effect alone outweighs the 12.3-point accuracy spread across model sizes.
In paired-world tests with constructed infeasible states, VIC-HTN executes 0 of 396 infeasible requests and refuses none of the 396 feasible controls at planning.
\end{abstract}

\section{Introduction}
\label{sec:intro}

Large language model (LLM) agents are moving from answering questions to taking actions: calling APIs, operating software, and submitting transactions \citep{yao2023react,li2024cryptotrade}.
Once model output executes directly, a hallucinated field triggers a real action with real consequences.
In these settings, agents compile unconstrained natural language (NL) into structured actions.
Execution-critical fields must come from a trusted symbolic model, and the agent must abstain when a request is under-specified.
We call this task \emph{verifiable intent compilation}.
\begin{figure}[t]
\centering
\includegraphics[width=\columnwidth]{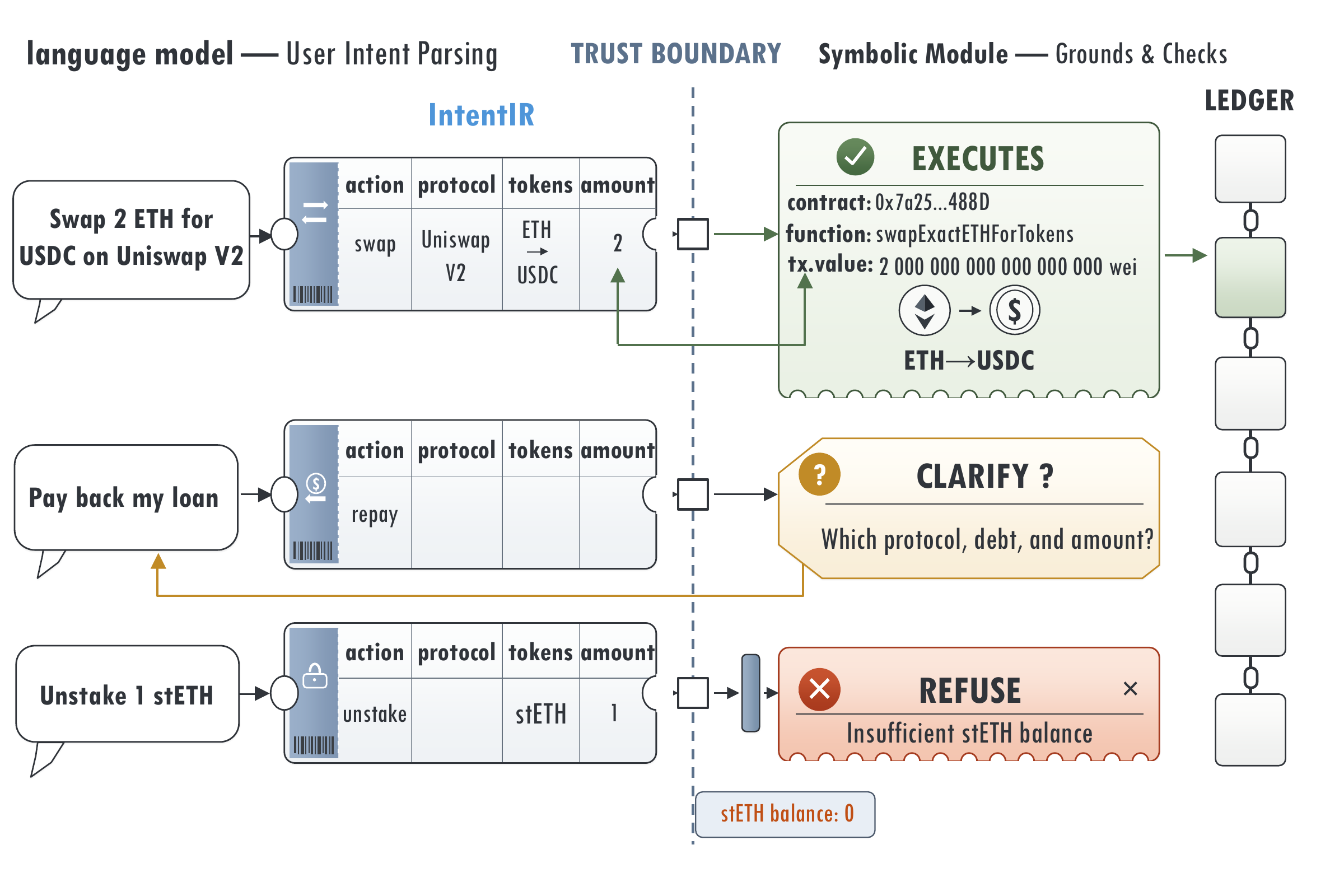}
\caption{One trust boundary, three outcomes.
The LLM populates only a typed \textsc{IntentIR}.
Deterministic lookup and state checks then execute valid calls, clarify missing slots, or refuse infeasible requests, keeping LLM-invented addresses, selectors, and base-unit amounts out of transactions.}
\label{fig:trust}
\end{figure}

We study this problem in decentralized finance (DeFi), a domain pairing high financial stakes with exact evaluation \citep{schar2021defi}.
Deployed Web3 agents convert requests such as ``Swap half my USDC for ETH on Uniswap V2, max 0.5\% slippage'' into swaps, loans, and leverage adjustments \citep{shen2025web3agents}.
A hallucinated address or misplaced decimal causes irreversible loss, and context-manipulation attacks have triggered unauthorized transfers \citep{patlan2025fakememories}.
Larger models reduce error rates, yet any remaining error carries unbounded cost.
Meanwhile, DeFi permits exact verification: actions compile to typed calldata on a deterministic virtual machine \citep{wood2014ethereum}, letting us replay ground truth and outputs on a pinned archive fork \citep{foundry2021}.

We argue that the LLM fits exactly one role: mapping unconstrained language onto a typed semantic representation.
We therefore build \textbf{VIC-HTN}\footnote{Code and benchmark repository: \url{https://github.com/kang-hong-29/VIC-HTN}}, short for \emph{Verifiable Intent Compilation via Hierarchical Task Networks}, treating the LLM as an \emph{untrusted parser}.
The parser emits only a declarative intent over a closed action vocabulary using token symbols and human-scale amounts.
Section~\ref{sec:method} details how a deterministic envelope then completes missing fields, plans hierarchically, grounds parameters, checks constraints, and refuses infeasible requests.
No code path propagates parser tokens into a contract address, scaled base-unit amount, or function selector, apart from two narrow exceptions in Section~\ref{sec:limitations}.
Figure~\ref{fig:trust} illustrates the three possible outcomes: execution, clarification, and refusal.
Concretely, ``swap 2 ETH for USDC on Uniswap V2'' parses only to (\texttt{swap}, Uniswap V2, ETH${\to}$USDC, 2).
Registry lookup then supplies the contract address, function selector, and scaled amount, keeping LLM-invented values out of transactions.
Under-specified requests such as ``Pay back my loan'' parse with missing protocol, debt, and amount slots and return a typed clarification.
When on-chain preconditions fail, such as ``Unstake 1 stETH'' with zero balance, VIC-HTN refuses the request before building any call.
Unlike runtime guardrails that catch bad transactions after assembly, VIC-HTN prevents hallucinated encodings from being constructed at compile time.

Evaluating such a compiler without overclaiming requires care in both benchmark and scoring.
Prior NL-to-transaction benchmarks give models raw contract addresses or generate requests from fixed templates \citep{pan2026intent2tx,yang2026evmquestbench}, so models never have to look up contract fields or parse free-form language.
They also score arguments against references with unverified executability, letting systems and benchmarks overclaim.
To address both, we build \textsc{Rivet}, 4,300 episodes grounded in real Ethereum mainnet transactions, including 300 mined multi-step composites.
An episode enters \textsc{Rivet} only if its ground-truth calldata re-executes on an archive fork pinned one block earlier.
For scoring, we pair argument accuracy with an executability breakdown against replay-verified calls, tracking whether each call passed a safety check or only completed grounding.

Our central finding is that deterministic symbolic stages drive most of the accuracy and safety gains, outweighing parser scale.
In summary, we make three contributions:
\begin{itemize}
\item We design VIC-HTN, a neuro-symbolic compiler that restricts the LLM to semantic parsing while keeping completion, hierarchical planning, grounding, verification, and refusal deterministic and separately ablatable.
\item We build \textsc{Rivet}, a 4,300-episode replay-verified DeFi benchmark of real mainnet transactions, including 300 mined multi-step composites, paired with an executability breakdown and tri-state safety accounting.
\item We evaluate nine parsers from 4B-effective to 284B parameters and show that VIC-HTN beats each model's strongest LLM-only baseline by \textbf{9.6--35.1pp}, narrowing the spread across model sizes to 12.3pp.
Deterministic completion alone accounts for \textbf{27.4--28.0pp} overall and \textbf{56.4--63.5pp} on multi-step composites.
In paired safety tests of 396 infeasible requests and 396 feasible controls, VIC-HTN executes \textbf{0} infeasible transactions and refuses no feasible request at planning.
\end{itemize}

\begin{figure*}[t]
\centering
\includegraphics[width=\textwidth]{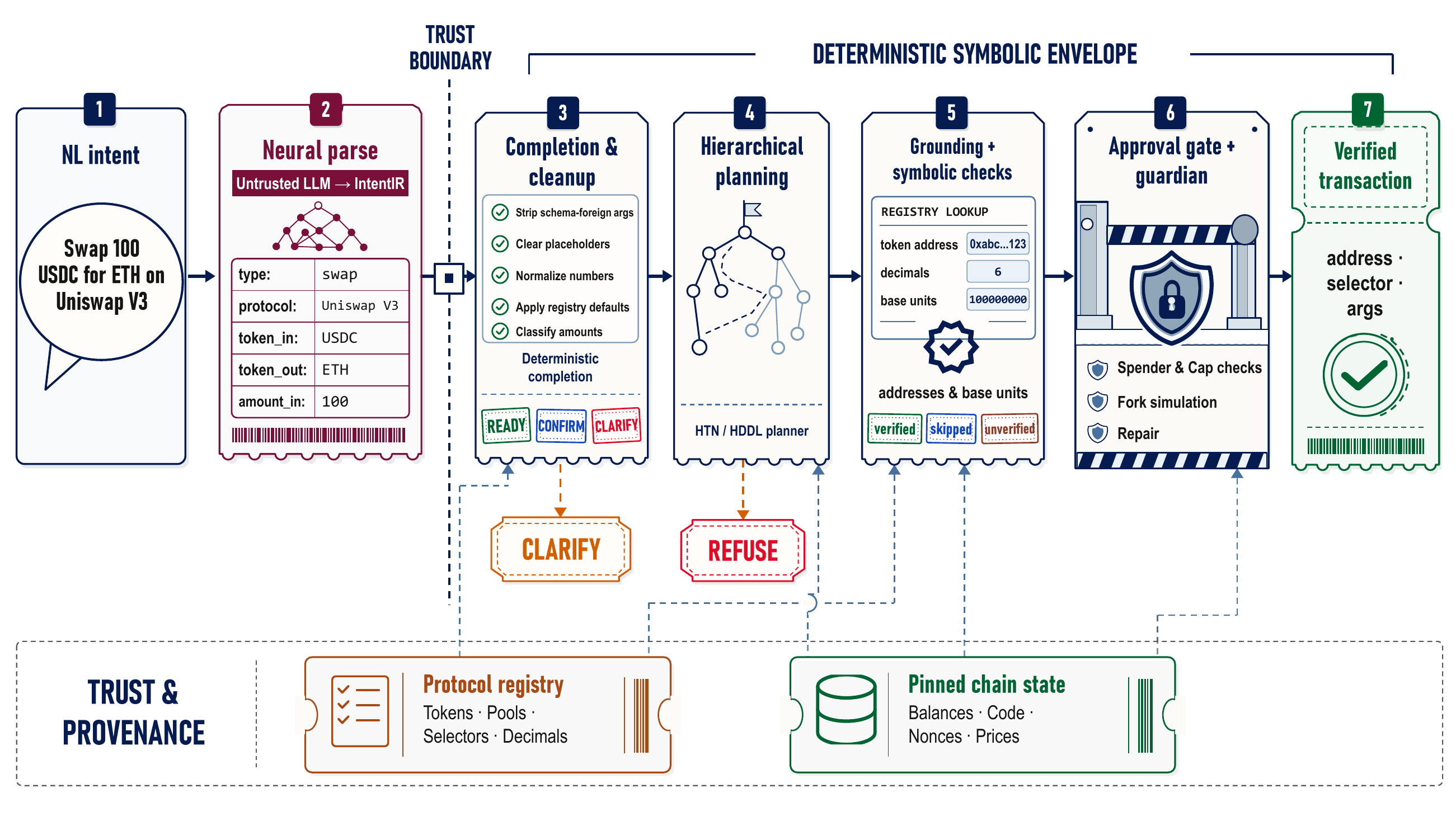}
\caption{The VIC-HTN pipeline.
The LLM crosses the trust boundary once in stage 2 to emit a declarative \textsc{IntentIR}, and stages 3--6 deterministically derive addresses, selectors, and base-unit amounts from the registry and pinned chain state.}
\label{fig:pipeline}
\end{figure*}

\section{Related Work}
\label{sec:related}

\paragraph{LLMs with symbolic engines.}
A growing line of work restricts LLMs to semantic translation and delegates formal reasoning to a sound symbolic engine.
In logical reasoning, systems like Logic-LM, SatLM, and LINC translate text into formal formulas for external solvers \citep{pan2023logiclm,ye2023satlm,olausson2023linc,ryu2025divide}, while SymbCoT verifies reasoning with symbolic chains of thought \citep{xu2024symbcot}.
Text-to-SQL systems similarly compile questions against a trusted database schema \citep{li2023bird,lei2025spider2}.
In planning, LLMs remain unreliable direct planners \citep{valmeekam2023planbench} but work well as domain builders and translators \citep{liu2023llmp,guan2023leveraging,chen2024autotamp}.
We build on classical HTN planning \citep{erol1994htn,nau2003shop2} over a Hierarchical Domain Definition Language (HDDL) style specification \citep{holler2020hddl}.
Unlike ChatHTN \citep{munozavila2025chathtn}, which interleaves LLM and symbolic decompositions, VIC-HTN keeps neural output outside the planner and seeds preconditions from live chain state.
Irreversible execution also requires deterministic completion and typed abstention.

\paragraph{Blockchain agents and runtime guardrails.}
When agents execute directly from LLM output, runtime guardrails inspect actions after generation via LM-emulated sandboxes, policy domain-specific languages (DSLs), or solver-checked privilege rules \citep{ruan2024toolemu,xiang2025guardagent,wang2026agentspec,shi2025progent,chen2025shieldagent}.
VIC-HTN instead acts at compile time and reports which safety checks actually evaluated.
Recent benchmarks evaluate general agent safety and authorization \citep{luo2025agentauditor,xu2026masdrift} alongside blockchain-agent tasks \citep{pan2026omniintent,yao2026arbiter,huang2025dmind}.
The closest two, Intent2Tx and EVM-QuestBench, score direct LLM generation in simplified settings that give models raw contract addresses \citep{pan2026intent2tx,yang2026evmquestbench}.
EVM-QuestBench also draws all requests from 373 templates and replaces several protocol families with test contracts.
\textsc{Rivet} differs in three ways: it gates ground-truth episodes by replay verification, compiles through a deterministic envelope with typed abstention and hidden registry lookup, and scores safety via infeasible-execution and over-refusal tests.

\section{The VIC-HTN Pipeline}
\label{sec:method}

Figure~\ref{fig:pipeline} overviews VIC-HTN, isolating the LLM to semantic parsing while keeping downstream compilation deterministic.
Let $R$ be the protocol registry of tokens, contracts, selectors, and decimals, let $\sigma_B$ be the chain state pinned at block $B$, and let $\mathcal{C}$ be the set of encoded on-chain calls.
VIC-HTN compiles an NL request $u$ via the mapping
\begin{equation}
\Pi(u;\,R,\sigma_B)\;\in\;\mathcal{C}^{*}\;\cup\;
\{\textsc{Clarify}(q),\,\textsc{Refuse}(\rho)\},
\label{eq:compile}
\end{equation}
returning either a call sequence $\langle c_1,\dots,c_k\rangle \in \mathcal{C}^{*}$ of calls $c_i=(\mathit{addr}_i,\mathit{sel}_i,\mathit{args}_i)$ with contract address, selector, and Application Binary Interface (ABI)-encoded arguments, or a typed \emph{abstention}: a clarification $q$ or an infeasibility refusal $\rho$.
Because only semantic parsing requires an LLM, $\Pi$ factors as
\begin{equation}
\Pi \;=\; \underbrace{\mathsf{Guard}\circ\mathsf{Ground}\circ
\mathsf{Plan}\circ\mathsf{DCP}}_{\text{deterministic in }(R,\,\sigma_B)}
\circ\;\mathsf{Parse}_\theta.
\label{eq:factor}
\end{equation}
Only $\mathsf{Parse}_\theta$ is neural, shown as stage 2 in Figure~\ref{fig:pipeline} and detailed in Section~\ref{sec:parse}.
It outputs an \textsc{IntentIR}, defined in Section~\ref{sec:ship}.
The deterministic stages match stages 3--6 of Figure~\ref{fig:pipeline}: completion and cleanup $\mathsf{DCP}$ in Section~\ref{sec:dcp}, HTN planning $\mathsf{Plan}$ in Section~\ref{sec:planning}, grounding and verification $\mathsf{Ground}$ in Section~\ref{sec:grounding}, and runtime guarding $\mathsf{Guard}$ in Section~\ref{sec:guardian}.
The deterministic stages enforce an \emph{interface invariant}: every $\mathit{addr}_i$ and $\mathit{sel}_i$ comes from registry lookup, and every base-unit amount derives from an \textsc{IntentIR} literal scaled by registry decimals or pinned chain state.
For ``Swap 100 USDC for ETH on Uniswap V3'' in Figure~\ref{fig:pipeline}, the parser emits only token symbols and \texttt{100}.
The envelope looks up the address and scales \texttt{100} by 6 decimals into $10^8$ base units.
The parse picks \emph{which} derivation runs, never its output.

\paragraph{Threat model.}
The user request and LLM output are untrusted, while the registry, ABI schemas, pinned chain state, and deterministic checkers are trusted.
An adversary may induce hallucinated, ambiguous, or under-specified parses, but cannot alter $R$ or $\sigma_B$.
Malicious protocols, compromised registries, and out-of-model vulnerabilities are out of scope.

\subsection{Intent Representation}
\label{sec:ship}

The single typed boundary between the neural and symbolic halves is \textsc{IntentIR}, a declarative DSL whose full machine-checked grammar appears in Appendix~\ref{app:ir}.
An intent $\iota=\langle a_1,\dots,a_m;\,\kappa\rangle$ lists actions $a_i=(\mathit{type}_i,\mathit{proto}_i,\mathit{args}_i)$ and constraints $\kappa$.
Each $\mathit{type}_i$ comes from a closed registry vocabulary, and $\mathit{proto}_i$ names a protocol alias.
The arguments $\mathit{args}_i$ hold only names and human-scale quantities: token symbols, amounts like ``100 USDC'', and declarative bounds like ``max 0.5\% slippage''.
Because we derive addresses, selectors, and base units downstream from $(R,\sigma_B)$, $\iota$ is never executable as written.
Missing required arguments are represented directly in the schema so parsing never crashes and validators can emit typed clarification requests.
At the type level, we separate vague quantities like ``half'' from missing amounts, so ambiguous requests never default to a full-balance action.

\subsection{Neural Perception with Deterministic Scaffolding}
\label{sec:parse}

\paragraph{Element extraction layer (EEL).}
Before the LLM runs, a deterministic pass scans the user request with lexical rules and registry lookups to extract candidate quantities, token symbols, protocol names, explicit addresses, and fee tiers.
We prompt the LLM to \emph{bind} these spans, though a hallucinated amount can still reach grounding as a neural error.
We hard-enforce addresses alone.
Any address absent from both the request and registry is cleared into a clarification, and any beneficiary or target account must be the user's own or explicitly named.
We also use extracted candidates to fill an unspecified vault when only one registered vault matches, and to assign arguments to repeated steps, such as two deposits, in stated order.

\paragraph{Decomposed parsing.}
We split parsing into three constrained stages.
Stage~A picks action types from the closed vocabulary.
Stage~B binds arguments in two passes: free-form reasoning then strict JSON, so schema-forced decoding cannot suppress reasoning.
Stage~C extracts constraints when lexical hints appear.
Only a Stage~A failure aborts parsing.
Later failures yield a partial intent that downstream policy completes from state or turns into a clarification.

\subsection{Deterministic Completion and Cleanup}
\label{sec:dcp}

Before planning, a deterministic schema filter, called \emph{Evaluator} in Section~\ref{sec:ablation}, removes arguments or clarifications disallowed by the action's schema.
A cleanup pass strips placeholders like ``unknown'' so missing fields stay empty, and normalizes numbers like ``4.5k'' and ``1,593.31''.
The \emph{Deterministic Completion Policy} (DCP) then checks whether each action $a$ is ready to execute.
DCP applies registry defaults and classifies each amount as numeric, resolvable from state, ambiguous, missing, or computed.
It then maps $(a,R,\sigma_B)$ to \textsc{Ready}, \textsc{NeedsConfirmation}, or \textsc{NeedsClarification}.
The last outcome short-circuits into the \textsc{Clarify} branch of Eq.~\eqref{eq:compile}.
DCP fills missing fields only when chain state uniquely fixes them, such as the user's balance for ``swap everything'' or an open position's on-chain ID.
Otherwise, it asks the user.
DCP is pure deterministic policy over intent and state, driving the largest gain in Section~\ref{sec:ablation}.

\subsection{Hierarchical Planning}
\label{sec:planning}

HTN planning over an HDDL-style domain decomposes the intent into a \emph{plan skeleton} of primitive tasks like approve, swap, and deposit.
Each of the 23 operations is a task with preconditions over chain-seeded Boolean flags: \texttt{has\_balance}, \texttt{has\_collateral}, and \texttt{is\_healthy}.
If on-chain preconditions fail, such as insufficient balance or a nonexistent position, the planner can refuse the request before grounding.
Section~\ref{sec:refusal} quantifies these refusals.
Each plan terminates in protocol handlers emitting only registry aliases and symbolic placeholders including \texttt{USER}, \texttt{MAX}, and fee tags, and unresolvable protocols raise plan errors.

\paragraph{State enrichment and precondition re-planning.}
We read grounding state from $\sigma_B$, the state of the archive fork pinned one block before the episode.
This state covers balances, open positions, risk metrics, and market data such as pool ticks, vault rates, and best-quote fee tiers.
A deterministic precondition pass rewrites failing plans into valid equivalents, keeping a rewrite only if re-planning succeeds.
For example, opening a position when one already exists would revert, so we rewrite it into calls adjusting the active position's collateral or debt.
Similarly, we route an unnamed deposit to the unique funded protocol.
Without a state snapshot, we leave every plan untouched: rewrites trigger only on confirmed on-chain state.

\subsection{Grounding and Symbolic Verification}
\label{sec:grounding}

The grounder resolves every symbolic parameter from $R$, $\sigma_B$, and recorded quotes via auditable derivations.
It maps token symbols to addresses by registry lookup, scales human amounts to base units using registry decimals, and converts declarative constraints into exact integer bounds.
External quote services supply expected swap amounts, while our verifiers check inequalities against them.
Unstated execution details, such as pool fee tiers, resolve from recorded market state with a registry heuristic fallback.
Next, 38 per-action verifiers check risk thresholds, slippage bounds, and structural preconditions using exact arithmetic.
Because they share the grounder's conversion routines, every checked value equals the encoded value.
Unresolvable aliases or unencodable calls fail safely without emitting a call, and an approval gate checks the spender and allowance cap against the planned route.

\paragraph{Tri-state verification accounting.}
Grounding proves nothing about safety unless a constraint runs.
We therefore tag each grounded call as \emph{verified} when a named constraint passed, \emph{skipped} when a verifier ran with no applicable constraint, or \emph{unverified} when no check confirmed it.
Skipped calls typically reflect missing oracle data.
Grounding alone never earns \emph{verified}.
We check risk thresholds like minimum collateralization ratios cumulatively across steps: confirmed violations trigger refusal, while checks blocked by incomplete state are logged as unverified.
This accounting leaves scores unchanged and shows how much output was checked.

\subsection{Runtime Guarding and Repair}
\label{sec:guardian}

When fork simulation is available, a logical guardian checks simulated effects against intent-derived invariants and blocks violating plans.
A repair loop can fix a single blocking error automatically.
It applies a fix only if user-supplied arguments stay unchanged and every numeric amount appears verbatim in the request.
Otherwise, VIC-HTN asks for confirmation or refuses the plan.

\section{RIVET: A Replay-Verified Intent Benchmark}
\label{sec:benchmark}

Evaluating intent compilation requires trustworthy ground truth, yet prior datasets synthesize targets or accept references whose executability is unknown \citep{pan2026intent2tx,yang2026evmquestbench}.
In \textsc{Rivet}, short for \emph{replay-verified transactions}, every ground truth is a real user's Ethereum mainnet transaction \citep{wood2014ethereum}.
\emph{Replay verification acts as an inclusion gate}: an episode enters \textsc{Rivet} only if its calldata re-executes on an archive fork pinned one block earlier.
All 4,300 episodes pass this gate: 4,000 single-action L1 episodes across 20 types, 200 each, plus 270 L2 and 30 L3 multi-step composites over 44 recurring patterns.
In total, \textsc{Rivet} covers 23 action types, three appearing only in composites, across 15 contracts in 8 protocol families.
These span Liquity for collateralized debt \citep{lauko2021liquity}, Aave~V3 for lending \citep{aave2020whitepaper}, Uniswap V2 and V3 for swaps and liquidity \citep{adams2020uniswap,adams2021uniswap}, WETH9 for wrapping, Lido and Rocket Pool for liquid staking \citep{lido2020staking,rugendyke2020rocketpool}, and ERC-4626 vaults \citep{santoro2022erc4626}.
The corpus contains 12,900 NL variants across three styles per episode, with full construction details in Appendix~\ref{app:benchmark} and metrics in Section~\ref{sec:setup}.

\paragraph{Construction.}
We mine candidate transactions from the public Ethereum dataset and decode them into typed steps.
We run replay gating \emph{before} the 200-episode per-action cap, filling scarce actions by widening the historical block window, never by synthesis.
L2 and L3 composites are real multi-step wallet sequences that we replay end-to-end on one fork with prerequisite allowances and positions already present.

\paragraph{NL as an ambiguity gradient.}
Each episode carries three phrasing styles: \emph{formal} with full details, \emph{casual} in chat style, and \emph{goal-oriented}, which frames the outcome while omitting amounts and protocol.
A separate authoring LLM outside our nine evaluated models primarily generates these variants under a mechanically validated contract.
Request generation and audit details appear in Appendix~\ref{app:benchmark}.
Every amount and address must appear verbatim in the first two styles and is prohibited in the third.
Under-specification thus becomes a measured axis: ``close out my position'' maps to different ground truths across users and requires on-chain state.
We supply that state only to the grounder and never expose it in the LLM prompt.

\section{Experiments}
\label{sec:experiments}

We evaluate VIC-HTN on \textsc{Rivet} across four questions: Section~\ref{sec:baselines} compares against LLM-only baselines, Section~\ref{sec:ablation} ablates the envelope and parser, Section~\ref{sec:exec} checks on-chain executability, and Section~\ref{sec:refusal} tests infeasible-request refusal.

\begin{table}[!t]
\centering
\small
\begin{tabular}{@{}lccc@{}}
\toprule
Metric (\%) & 8B & 27B & 35B-A3B \\
\midrule
Action match & 80.7 & 93.8 & 89.6 \\
Tx-args match & 85.4 & 95.8 & 92.3 \\
Tx-args (formal+casual) & 82.1 & 95.4 & 90.5 \\
Selector match & 85.7 & 96.7 & 93.2 \\
Encodable calldata & 94.8 & 99.2 & 97.8 \\
\bottomrule
\end{tabular}
\caption{\small \textbf{VIC-HTN on \textsc{Rivet}} over the 3{,}870-episode evaluation split.
Formal+casual excludes goal-oriented abstention rows.}
\label{tab:main}
\end{table}

\begin{table}[!t]
\centering
\small
\setlength{\tabcolsep}{3.5pt}
\begin{tabular}{@{}l|ccc|cc@{}}
\toprule
 & \multicolumn{3}{c|}{LLM-only} & \multicolumn{2}{c}{Symbolic envelope} \\
\cmidrule(lr){2-4}\cmidrule(lr){5-6}
Model & Direct & CoT & ReAct & VIC-HTN & $\Delta$ \\
\midrule
Gemma4-E4B        & 45.3 & 58.2 & 44.9 & \cellcolor{lightgreen!35}83.5 & $\mathbf{+25.3}$ \\
Qwen3-8B          & 46.2 & 50.2 & 39.9 & \cellcolor{lightgreen!35}85.3 & $\mathbf{+35.1}$ \\
Qwen3.5-9B        & 53.0 & 62.1 & 55.0 & \cellcolor{lightgreen!35}88.3 & $\mathbf{+26.2}$ \\
Mistral-Small-3.2 & 59.1 & 62.1 & 63.3 & \cellcolor{lightgreen!35}91.2 & $\mathbf{+27.9}$ \\
Gemma4-26B-A4B    & 64.8 & 72.5 & 64.7 & \cellcolor{lightgreen!35}89.1 & $\mathbf{+16.6}$ \\
Qwen3.6-27B       & \cellcolor{lightblue!35}76.5 & 75.5 & \cellcolor{lightblue!35}77.7 & \cellcolor{lightgreen!35}95.8 & $\mathbf{+18.1}$ \\
Qwen3.6-35B-A3B   & 61.2 & 71.8 & 67.9 & \cellcolor{lightgreen!35}92.3 & $\mathbf{+20.5}$ \\
GPT-OSS-120B      & 73.9 & 74.8 & 71.6 & \cellcolor{lightgreen!35}89.8 & $\mathbf{+15.0}$ \\
DeepSeek-V4-Flash & 71.6 & \cellcolor{lightblue!35}84.6 & 69.4 & \cellcolor{lightgreen!35}94.2 & $\mathbf{+9.6}$ \\
\midrule
Mean              & 61.3 & 68.0 & 61.6 & \cellcolor{lightgreen!35}89.9 & $\mathbf{+21.6}$ \\
\bottomrule
\end{tabular}
\caption{\small \textbf{Tx-args match (\%): LLM-only baselines vs.\ VIC-HTN across nine parsers} over 12{,}862 graded variants.
\colorbox{lightblue!35}{Blue} marks each baseline column's best, \colorbox{lightgreen!35}{green} marks VIC-HTN, and \textbf{bold} marks the gain over each model's best baseline.}
\label{tab:baselines}
\end{table}

\begin{figure}[t]
\centering
\includegraphics{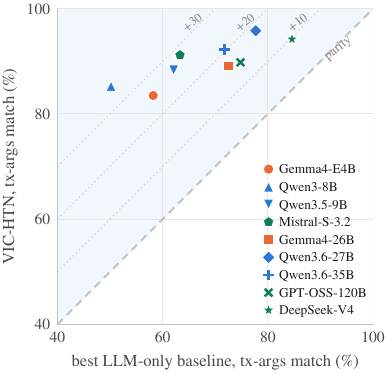}
\caption{\small \textbf{The envelope substitutes for scale.}
Each parser's best LLM-only baseline ($x$) vs.\ VIC-HTN ($y$), colored by family with unique per-model markers.}
\label{fig:scaling}
\end{figure}

\begin{figure*}[t]
\centering
\includegraphics{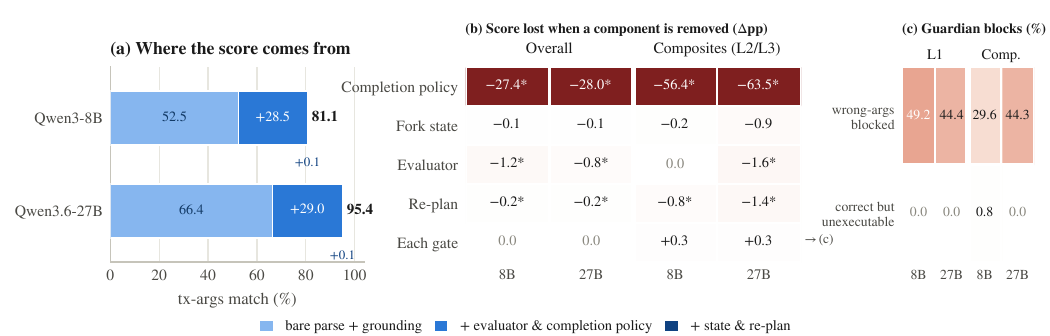}
\caption{\small \textbf{What the symbolic envelope contributes.}
(a)~Cumulative build-up of tx-args match, omitting zero-contribution stages.
(b)~Leave-one-out deltas vs.\ the full pipeline.
(c)~Guardian replay check: share of emitted transactions blocked per class and level.}
\label{fig:envelope}
\end{figure*}

\subsection{Setup}
\label{sec:setup}

We run detailed analyses on three open-weight reference parsers: dense Qwen3-8B \citep{yang2025qwen3}, dense Qwen3.6-27B \citep{qwen3.6-27b}, and mixture-of-experts Qwen3.6-35B-A3B \citep{qwen3.6-35b-a3b}.
For the full nine-model evaluation, we add Qwen3.5-9B \citep{qwen3.5}, Gemma4-E4B and Gemma4-26B-A4B \citep{gemma4release}, Mistral-Small-3.2 \citep{mistralsmall32}, GPT-OSS-120B \citep{gptoss2025}, and DeepSeek-V4-Flash \citep{deepseekv4flash}, spanning 4B-effective to 284B parameters.
We serve all models locally with constrained JSON decoding \citep{willard2023outlines,geng2023gcd,dong2025xgrammar} and read balances from the real fork to prevent ground-truth leakage.
We test deltas with exact paired McNemar tests, where $^{*}$ marks $p{<}0.05$ and ``n.s.'' marks non-significant.
Because the two mixture-of-experts models vary by ${\sim}1.5$pp across runs, we compare ablations within one run.

\paragraph{Metrics.}
We evaluate outputs at three levels: parsed intent, grounded calls, and executability.
First, \emph{action match} checks whether the parsed action sequence matches ground truth $\hat c$ via $\mathbf{1}[\tau(\Pi(u))=\tau(\hat c)]$.
Second, our headline metric, \emph{tx-args match}, checks that every grounded call matches ground-truth arguments via $\mathbf{1}[\mathit{args}(c_j)=\mathit{args}(\hat c_j)\;\forall j]$, excluding slippage bounds.
It also requires a direction-compatible action, so opposite actions like \texttt{repay} for \texttt{withdraw} score zero even when values match.
Table~\ref{tab:main} also reports \emph{selector match} and \emph{encodable calldata}, and Appendix~\ref{app:metrics} explains in detail why action match and tx-args match can diverge.
Third, Section~\ref{sec:exec}'s \emph{executability breakdown} classifies emitted calls across four cumulative levels: byte-identical calldata, provably benign differences, verified semantic equivalence, and executes with a differing outcome.
For both VIC-HTN and baselines, scoring credits proper abstention: returning \textsc{Clarify} for an omitted parameter earns credit, whereas fabricating a value scores zero.
Table~\ref{tab:main} and parser ablations evaluate on the 11,576-variant split of 3,870 episodes, while Table~\ref{tab:baselines} and envelope ablations cover all 12,862 gradeable variants of 12,900, excluding 38 argument-free or goal-only rows.

\subsection{Main Results and Baselines}
\label{sec:baselines}

\textbf{VIC-HTN beats every model's strongest LLM-only baseline by 9.6--35.1pp and narrows the gap across scales.}
Table~\ref{tab:main} reports VIC-HTN's headline metrics on the reference parsers, and Table~\ref{tab:baselines} compares against Direct structured generation, chain-of-thought (CoT) prompting \citep{wei2022cot}, and ReAct \citep{yao2023react} across all nine models.
The baselines are strong: they receive the closed action vocabulary plus the same registry tables, quotes, and fork balances as VIC-HTN's grounder.
They also share abstention credit and the same scorer.
Even the strongest standalone baseline, DeepSeek-V4-Flash CoT at 84.6\%, beats only the weakest VIC-HTN model, Gemma4-E4B at 83.5\%.
Per model, VIC-HTN beats that model's \emph{best} baseline by \textbf{+9.6} to \textbf{+35.1pp}, averaging \textbf{+21.6pp}.
Figure~\ref{fig:scaling} shows the practical impact.
Best baselines climb from 50.2\% to 84.6\% with scale, while Qwen3-8B ReAct in Table~\ref{tab:baselines} drops to 39.9\%.
VIC-HTN compresses all nine models into a 12.3pp band from 83.5\% to 95.8\%, letting compact 8B--9B models beat far larger standalone baselines.
This result is scoped to \textsc{Rivet}'s covered actions, and parsing remains non-trivial: a rule-based no-LLM front end in the same envelope reaches only 33.8\%.

\subsection{Ablation Study}
\label{sec:ablation}

We ablate the envelope with the parser fixed, then ablate the neural parser with the envelope fixed.

\subsubsection{Symbolic Envelope}

Figure~\ref{fig:envelope} ablates each envelope stage overall and on multi-step composites, using one saved parse per model to avoid sampling noise.
Replaying saved parses skips some parse-time lookups, so reference scores sit below Table~\ref{tab:baselines} at 81.1\% for 8B and 95.4\% for 27B.
Paired drops appear as 8B/27B ranges.

\paragraph{DCP dominates accuracy.}
Removing DCP cuts accuracy by \textbf{27.4--28.0pp} overall, over 2.2$\times$ the 12.3pp model spread, and \textbf{56.4--63.5pp} on composites.
Most of that overall drop, $24.0$--$24.7$pp, comes from goal-oriented requests, which omit amounts so DCP asks instead of guessing.
Even on formal and casual requests with stated amounts, DCP still adds $3.9$--$4.4$pp by filling registry defaults and state-derived fields.

\paragraph{State and re-planning target composites and safety.}
Precondition re-planning rewrites composite plans that would revert against active positions.
Removing it costs $0.2$pp overall, and $0.8$pp for 8B and $1.4$pp for 27B on composites.
Removing fork state changes accuracy by a non-significant $-0.1$pp.
Without state, DCP still earns abstention credit by asking whenever an amount is missing, so extra clarifications largely offset re-planning losses.
Fork state matters mainly for refusing infeasible requests in Section~\ref{sec:refusal}.

\paragraph{Verification gates protect safety.}
These gates block unsafe plans without editing arguments, so removing them leaves Figure~\ref{fig:envelope}(b) unchanged except for a non-significant $+0.3$pp increase on composites.
That increase comes from three reverting composites that the full pipeline refuses, whereas removing gates lets them pass and falsely score credit.
Because the scored pipeline evaluates compile-time gates only, we also test runtime guarding by replaying emitted calls on pinned forks outside scoring in Figure~\ref{fig:envelope}(c) and in Appendix~\ref{app:guardian}.
The guardian blocks only $29.6$--$49.2\%$ of wrong-argument calls, with a smaller L1 share for 27B.
Execution checks miss wrong values that still run cleanly, and stronger parsers make proportionally more such errors.

\subsubsection{Neural Parser}

\begin{figure}[t]
\centering
\includegraphics[width=\columnwidth]{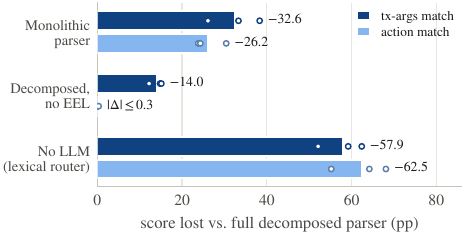}
\caption{\small \textbf{Neural-side ablations, envelope fixed.}
Bars show mean loss vs.\ the full parser, and dots show each reference model.}
\label{fig:neuro}
\end{figure}

Figure~\ref{fig:neuro} isolates the neural parser with the envelope fixed, with the full per-model grid in Appendix~\ref{app:neuro}.
Replacing three-stage parsing with one LLM call loses $26.1$--$38.3$pp on tx-args match and $23.8$--$30.4$pp on action match.
Dropping only EEL restores action match within $|\Delta|{\le}0.3$pp, yet still loses $12.2$--$15.1$pp on tx-args match.
Stage~A thus picks \emph{which action} to run, while EEL and two-phase binding select \emph{which values} to pass.
Replacing the LLM with a rule-based lexical parser inside the same envelope drops tx-args match to $33.8\%$, confirming the LLM's role.

\begin{table}[t]
\centering
\small
\begin{tabular}{@{}lccc@{}}
\toprule
Executability level (cumulative, \%) & 8B & 27B & 35B \\
\midrule
Byte-identical calldata & 41.1 & 46.2 & 44.7 \\
$+$ provably benign differences & 57.6 & 66.2 & 63.8 \\
$+$ verified semantic equivalence & 83.2 & 94.1 & 90.6 \\
$+$ executes, outcome differs & \textbf{85.5} & \textbf{96.9} & \textbf{93.0} \\
\midrule
Tx-args match on the same population & 85.4 & 96.2 & 92.8 \\
\bottomrule
\end{tabular}
\caption{\small \textbf{Executability breakdown}, scored on each episode's formal variant.
Of 4,300 episodes, 4,299 are classifiable.}
\label{tab:ladder}
\end{table}

\subsection{Does It Actually Execute?}
\label{sec:exec}

\textbf{Argument matching slightly understates certified executability in Table~\ref{tab:ladder}.}
Because argument checks do not run transactions, they could credit reverting calls or miss valid equivalents.
Table~\ref{tab:ladder} checks both by comparing emitted calls against replay-verified ground truth on the same pinned state, so byte-identical calldata is guaranteed to execute.
Episodes emitting extra calls beyond ground truth never count as executing.
For Qwen3.6-27B, 46.2\% of episodes emit byte-identical calldata, rising to 94.1\% with benign differences like deadlines and minor rounding plus verified semantic equivalents.
Adding calls that execute with a differing outcome reaches 96.9\%, above the 96.2\% tx-args score on the same episodes.
Across all three parsers, tx-args match is conservative by up to $0.7$pp because it misses some verified semantic equivalents.
The reverse error is rare: only about $0.2\%$ of episodes pass argument matching without certified execution, just $9$ or $10$ out of $4{,}299$ per parser.
Most emit an exact balance where the user passed a protocol's ``max'' constant, or pool deposits with different minimum bounds.

\begin{table}[t]
\centering
\small
\begin{tabular}{@{}lcc@{}}
\toprule
Infeasible arm ($n{=}396$) & \makecell{State-seeded\\HTN} & \makecell{Feasibility-\\blind} \\
\midrule
Refused at planning & 347 & 0 \\
Stopped at balance gate & 48 & 257 \\
Stopped at later symbolic gate & 1 & 54 \\
\emph{Executed an infeasible transaction} & \textbf{0} & \textbf{85} \\
\midrule
Feasible controls refused at planning & 0/396 & 0/396 \\
\bottomrule
\end{tabular}
\caption{\small \textbf{Refusal of infeasible intents.}
In the Section~\ref{sec:refusal} paired-world test, state-seeded HTN stops all 396 infeasible requests with no feasible controls refused at planning.}
\label{tab:refusal}
\end{table}

\subsection{Refusing Infeasible Intents}
\label{sec:refusal}

\textbf{State-seeded HTN stops all 396 infeasible requests with no feasible refusals at planning.}
We test safety in paired worlds by running each intent twice: once under an infeasible pre-state $\sigma^{-}$, such as zero token balance, and once under a feasible control $\sigma^{+}$.
The infeasible run must execute nothing, while the feasible control must satisfy $\Pi(u;R,\sigma^{+})\neq\textsc{Refuse}$.
We construct 396 valid pairs from real intents across eight state-gated action families, with full sampling and filtering details in Appendix~\ref{app:refusal}.
In Table~\ref{tab:refusal}, state-seeded HTN refuses 347 at planning and downstream gates stop 49: 48 at the balance gate and 1 at a later check.
This yields \textbf{zero infeasible executions}.
Feasibility-blind planning uses the same handlers without state preconditions and stops 311, letting \textbf{85} infeasible transactions execute, or \textbf{21.5\%}.
Neither planner refuses a feasible control at planning, so state-based refusal carries our safety case.

\section{Discussion and Conclusion}
\label{sec:limitations}

\paragraph{Limitations.}
VIC-HTN covers 23 operations across 15 contracts in 8 protocol families.
Operations such as dedicated leverage looping, restaking, and reward claims remain out of scope.
We evaluate only on DeFi, and this design should transfer only to domains with a closed action set, trusted state for grounding, and machine-checkable safety constraints backed by an execution oracle.
While \textsc{Rivet}'s transactions and states are real, its requests are model-authored and balanced across actions.
Because we have not yet deployed VIC-HTN in a live system, its behavior on real user requests and natural usage patterns remains unevaluated.

\paragraph{Verification boundaries.}
VIC-HTN's verifiers run exact arithmetic and structural checks, not theorem proving.
They cover standard DeFi constraints, but not properties requiring quantification or protocol-level reasoning.
When inputs are missing, tri-state accounting marks checks as \emph{skipped} rather than passing them silently.
Our registry-only rule allows two narrow exceptions: an address written in the request and a default decimal rule for unregistered tokens.

\paragraph{Conclusion.}
We presented VIC-HTN, a neuro-symbolic compiler that treats the LLM solely as an untrusted parser, and \textsc{Rivet}, a benchmark grounded in replay-verified history.
Together, they show that most of the difficulty lies outside semantic parsing.
When we keep completion, planning, grounding, and verification deterministic, nine parsers from 4B-effective to 284B parameters beat their strongest LLM-only baselines by 9.6--35.1pp yet finish within a 12.3-point band.
Deterministic completion fills in or asks for unstated values, and removing it alone costs more than that entire band.
Safety rests on the same split: critical fields come from the registry and chain state rather than model output.
Across 396 infeasible intents, zero execute, with 347 refused at planning and 49 stopped downstream.

\section*{Acknowledgments}
This work was supported in part by Theseus AI Labs, Calcul Qu\'{e}bec and the Digital Research Alliance of Canada.

\bibliography{references}

@inproceedings{pan2023logiclm,
    title = "Logic-{LM}: Empowering Large Language Models with Symbolic Solvers for Faithful Logical Reasoning",
    author = "Pan, Liangming  and
      Albalak, Alon  and
      Wang, Xinyi  and
      Wang, William",
    editor = "Bouamor, Houda  and
      Pino, Juan  and
      Bali, Kalika",
    booktitle = "Findings of the Association for Computational Linguistics: EMNLP 2023",
    month = dec,
    year = "2023",
    address = "Singapore",
    publisher = "Association for Computational Linguistics",
    url = "https://aclanthology.org/2023.findings-emnlp.248/",
    doi = "10.18653/v1/2023.findings-emnlp.248",
    pages = "3806--3824"
}

@misc{liu2023llmp,
      title={LLM+P: Empowering Large Language Models with Optimal Planning Proficiency}, 
      author={Bo Liu and Yuqian Jiang and Xiaohan Zhang and Qiang Liu and Shiqi Zhang and Joydeep Biswas and Peter Stone},
      year={2023},
      eprint={2304.11477},
      archivePrefix={arXiv},
      primaryClass={cs.AI},
      url={https://arxiv.org/abs/2304.11477}, 
}

@article{ye2023satlm,
  title={{SatLM}: Satisfiability-aided language models using declarative prompting},
  author={Ye, Xi and Chen, Qiaochu and Dillig, Isil and Durrett, Greg},
  journal={Advances in Neural Information Processing Systems},
  volume={36},
  pages={45548--45580},
  year={2023}
}

@inproceedings{olausson2023linc,
  title={LINC: A neurosymbolic approach for logical reasoning by combining language models with first-order logic provers},
  author={Olausson, Theo and Gu, Alex and Lipkin, Ben and Zhang, Cedegao and Solar-Lezama, Armando and Tenenbaum, Joshua and Levy, Roger},
  booktitle={Proceedings of the 2023 Conference on Empirical Methods in Natural Language Processing},
  pages={5153--5176},
  year={2023}
}

@inproceedings{xu2024symbcot,
  title={Faithful logical reasoning via symbolic chain-of-thought},
  author={Xu, Jundong and Fei, Hao and Pan, Liangming and Liu, Qian and Lee, Mong-Li and Hsu, Wynne},
  booktitle={Proceedings of the 62nd Annual Meeting of the Association for Computational Linguistics (Volume 1: Long Papers)},
  pages={13326--13365},
  year={2024}
}

@inproceedings{ryu2025divide,
  title={Divide and translate: Compositional first-order logic translation and verification for complex logical reasoning},
  author={Ryu, Hyun and Kim, Gyeongman and Lee, Hyemin S and Yang, Eunho},
  booktitle={International Conference on Learning Representations},
  volume={2025},
  pages={24935--24964},
  year={2025}
}

@inproceedings{li2024cryptotrade,
  title={CryptoTrade: A reflective LLM-based agent to guide zero-shot cryptocurrency trading},
  author={Li, Yuan and Luo, Bingqiao and Wang, Qian and Chen, Nuo and Liu, Xu and He, Bingsheng},
  booktitle={Proceedings of the 2024 Conference on Empirical Methods in Natural Language Processing},
  pages={1094--1106},
  year={2024}
}

@article{pan2026intent2tx,
  title={Intent2Tx: Benchmarking LLMs for Translating Natural Language Intents into Ethereum Transactions},
  author={Pan, Zhuoran and Li, Yue and Guan, Zhi and Hu, Jianbin and Chen, Zhong},
  journal={arXiv preprint arXiv:2604.27763},
  year={2026}
}

@inproceedings{yang2026evmquestbench,
  title={EVM-QuestBench: An Execution-Grounded Benchmark for Natural-Language Transaction Code Generation},
  author={Yang, Pei and Chen, Wanyi and Wang, Ke and Ai, Lynn and Yang, Eric and Shi, Tianyu},
  booktitle={Proceedings of the 64th Annual Meeting of the Association for Computational Linguistics (Volume 1: Long Papers)},
  pages={35513--35529},
  year={2026}
}

@article{huang2025dmind,
  title={DMind Benchmark: Toward a Holistic Assessment of LLM Capabilities across the Web3 Domain},
  author={Huang, Enhao and Sun, Pengyu and Lin, Zixin and Chen, Alex and Ouyang, Joey and Wang, Haobo and Hu, Kaichun and Yi, James and Li, Frank and Zhang, Zhiyu and others},
  journal={arXiv preprint arXiv:2504.16116},
  year={2025}
}

@article{shen2025web3agents,
  title={Web3 x AI Agents: Landscape, Integrations, and Foundational Challenges},
  author={Shen, Yiming and Zhang, Jiashuo and Shao, Zhenzhe and Luo, Wenxuan and Wang, Yanlin and Chen, Ting and Zheng, Zibin and Chen, Jiachi},
  journal={arXiv preprint arXiv:2508.02773},
  year={2025}
}

@article{patlan2025fakememories,
  title={Real {AI} agents with fake memories: Fatal context manipulation attacks on {Web3} agents},
  author={Patlan, Atharv Singh and Sheng, Peiyao and Hebbar, S Ashwin and Mittal, Prateek and Viswanath, Pramod},
  journal={arXiv preprint arXiv:2503.16248},
  year={2025}
}

@inproceedings{yao2026arbiter,
  title     = {Auditable {LLM} Arbiter for {DeFi} Security: A Hybrid Graph-of-Thoughts Approach to Intent--Transaction Alignment},
  author    = {Yao, Duanyi and Jagannath, Siddhartha and Aroso, Baltasar and Krishnan, Vyas and Zhao, Ding},
  booktitle = {NDSS Workshop on the Latest Advances in Security and Trust (LAST-X)},
  year      = {2026},
  note      = {DOI 10.14722/last-x.2026.23046}
}

@article{pan2026omniintent,
  title={OMNIINTENT: A Trusted Intent-Centric Framework for User-Friendly Web3},
  author={Pan, Zhuoran and Li, Yue and Guan, Zhi and Hu, Jianbin and Chen, Zhong},
  journal={arXiv preprint arXiv:2603.04168},
  year={2026}
}

@article{luo2025agentauditor,
  title={{AgentAuditor}: Human-level safety and security evaluation for {LLM} agents},
  author={Luo, Hanjun and Dai, Shenyu and Ni, Chiming and Li, Xinfeng and Zhang, Guibin and Wang, Kun and Liu, Tongliang and Salam, Hanan},
  journal={Advances in Neural Information Processing Systems},
  volume={38},
  pages={48268--48325},
  year={2025}
}

@article{xu2026masdrift,
  title={{MASDrift}: Benchmarking authorization preservation across multi-agent architectures},
  author={Xu, Zhuoning and Zhang, Xiucheng and Luo, Hanjun and Jin, Yingbin and Dong, Yinpeng and Salam, Hanan},
  journal={arXiv preprint arXiv:2608.07556},
  year={2026}
}

@inproceedings{lei2025spider2,
  title={Spider 2.0: Evaluating language models on real-world enterprise {Text-to-SQL} workflows},
  author={Lei, Fangyu and Chen, Jixuan and Ye, Yuxiao and Cao, Ruisheng and Shin, Dongchan and Su, Hongjin and Suo, Zhaoqing and Gao, Hongcheng and Hu, Wenjing and Yin, Pengcheng and others},
  booktitle={International Conference on Learning Representations},
  volume={2025},
  pages={28691--28735},
  year={2025}
}

@article{li2023bird,
  title={Can {LLM} already serve as a database interface? A big bench for large-scale database grounded {Text-to-SQLs}},
  author={Li, Jinyang and Hui, Binyuan and Qu, Ge and Yang, Jiaxi and Li, Binhua and Li, Bowen and Wang, Bailin and Qin, Bowen and Geng, Ruiying and Huo, Nan and others},
  journal={Advances in Neural Information Processing Systems},
  volume={36},
  pages={42330--42357},
  year={2023}
}

@article{dong2025xgrammar,
  title={{XGrammar}: Flexible and efficient structured generation engine for large language models},
  author={Dong, Yixin and Ruan, Charlie F and Cai, Yaxing and Xu, Ziyi and Zhao, Yilong and Lai, Ruihang and Chen, Tianqi},
  journal={Proceedings of Machine Learning and Systems},
  volume={7},
  year={2025}
}

@article{willard2023outlines,
  title={Efficient guided generation for large language models},
  author={Willard, Brandon T and Louf, R{\'e}mi},
  journal={arXiv preprint arXiv:2307.09702},
  year={2023}
}

@inproceedings{geng2023gcd,
  title={Grammar-constrained decoding for structured NLP tasks without finetuning},
  author={Geng, Saibo and Josifoski, Martin and Peyrard, Maxime and West, Robert},
  booktitle={Proceedings of the 2023 Conference on Empirical Methods in Natural Language Processing},
  pages={10932--10952},
  year={2023}
}

@article{guan2023leveraging,
  title={Leveraging pre-trained large language models to construct and utilize world models for model-based task planning},
  author={Guan, Lin and Valmeekam, Karthik and Sreedharan, Sarath and Kambhampati, Subbarao},
  journal={Advances in Neural Information Processing Systems},
  volume={36},
  pages={79081--79094},
  year={2023}
}

@inproceedings{chen2024autotamp,
  title={{AutoTAMP}: Autoregressive task and motion planning with {LLMs} as translators and checkers},
  author={Chen, Yongchao and Arkin, Jacob and Dawson, Charles and Zhang, Yang and Roy, Nicholas and Fan, Chuchu},
  booktitle={2024 IEEE International Conference on Robotics and Automation (ICRA)},
  pages={6695--6702},
  year={2024},
  organization={IEEE}
}

@article{valmeekam2023planbench,
  title={{PlanBench}: An extensible benchmark for evaluating large language models on planning and reasoning about change},
  author={Valmeekam, Karthik and Marquez, Matthew and Olmo, Alberto and Sreedharan, Sarath and Kambhampati, Subbarao},
  journal={Advances in Neural Information Processing Systems},
  volume={36},
  pages={38975--38987},
  year={2023},
}

@InProceedings{munozavila2025chathtn,
  title = 	 {ChatHTN: Interleaving Approximate (LLM) and Symbolic HTN Planning},
  author =       {Mu\~noz-Avila, H\'ector and Aha, David W. and Rizzo, Paola},
  booktitle = 	 {Proceedings of the International Conference on Neuro-symbolic Systems},
  pages = 	 {446--458},
  year = 	 {2025},
  editor = 	 {Pappas, George and Ravikumar, Pradeep and Seshia, Sanjit A.},
  volume = 	 {288},
  series = 	 {Proceedings of Machine Learning Research},
  month = 	 {28--30 May},
  publisher =    {PMLR},
  url = 	 {https://proceedings.mlr.press/v288/munoz-avila25a.html}
}

@inproceedings{erol1994htn,
  title={HTN planning: Complexity and expressivity},
  author={Erol, Kutluhan and Hendler, James and Nau, Dana S},
  booktitle={AAAI},
  volume={94},
  pages={1123--1128},
  year={1994}
}

@article{nau2003shop2,
  title={SHOP2: An HTN planning system},
  author={Nau, Dana S and Au, Tsz-Chiu and Ilghami, Okhtay and Kuter, Ugur and Murdock, J William and Wu, Dan and Yaman, Fusun},
  journal={Journal of Artificial Intelligence Research},
  volume={20},
  pages={379--404},
  year={2003}
}

@inproceedings{holler2020hddl,
  title={HDDL: An extension to PDDL for expressing hierarchical planning problems},
  author={H{\"o}ller, Daniel and Behnke, Gregor and Bercher, Pascal and Biundo, Susanne and Fiorino, Humbert and Pellier, Damien and Alford, Ron},
  booktitle={Proceedings of the AAAI Conference on Artificial Intelligence},
  volume={34},
  pages={9883--9891},
  year={2020}
}

@inproceedings{ruan2024toolemu,
  title={Identifying the risks of {LM} agents with an {LM}-emulated sandbox},
  author={Ruan, Yangjun and Dong, Honghua and Wang, Andrew and Pitis, Silviu and Zhou, Yongchao and Ba, Jimmy and Dubois, Yann and Maddison, Chris and Hashimoto, Tatsunori},
  booktitle={International Conference on Learning Representations},
  volume={2024},
  pages={27031--27098},
  year={2024}
}

@article{xiang2025guardagent,
  title={{GuardAgent}: Safeguard {LLM} agents by a guard agent via knowledge-enabled reasoning},
  author={Xiang, Zhen and Zheng, Linzhi and Li, Yanjie and Hong, Junyuan and Li, Qinbin and Xie, Han and Zhang, Jiawei and Xiong, Zidi and Xie, Chulin and Yang, Carl and others},
  journal={arXiv preprint arXiv:2406.09187},
  year={2024}
}

@inproceedings{wang2026agentspec,
  title={{AgentSpec}: Customizable runtime enforcement for safe and reliable {LLM} agents},
  author={Wang, Haoyu and Poskitt, Christopher M and Sun, Jun},
  booktitle={Proceedings of the IEEE/ACM International Conference on Software Engineering, ICSE},
  pages={12--18},
  year={2026}
}

@inproceedings{chen2025shieldagent,
author = {Chen, Zhaorun and Kang, Mintong and Li, Bo},
title = {SHIELDAGENT: shielding agents via verifiable safety policy reasoning},
year = {2025},
publisher = {JMLR.org},
booktitle = {Proceedings of the 42nd International Conference on Machine Learning},
articleno = {315},
numpages = {32},
location = {Vancouver, Canada},
series = {ICML'25}
}

@article{shi2025progent,
  title={{Progent}: Programmable privilege control for {LLM} agents},
  author={Shi, Tianneng and He, Jingxuan and Wang, Zhun and Wu, Linyu and Li, Hongwei and Guo, Wenbo and Song, Dawn},
  journal={arXiv preprint arXiv:2504.11703},
  year={2025}
}

@article{wei2022cot,
  title={Chain-of-thought prompting elicits reasoning in large language models},
  author={Wei, Jason and Wang, Xuezhi and Schuurmans, Dale and Bosma, Maarten and Xia, Fei and Chi, Ed and Le, Quoc V and Zhou, Denny and others},
  journal={Advances in Neural Information Processing Systems},
  volume={35},
  pages={24824--24837},
  year={2022}
}

@inproceedings{yao2023react,
  title={ReAct: Synergizing Reasoning and Acting in Language Models},
  author={Yao, Shunyu and Zhao, Jeffrey and Yu, Dian and Du, Nan and Shafran, Izhak and Narasimhan, Karthik and Cao, Yuan},
  booktitle={International Conference on Learning Representations (ICLR)},
  year={2023}
}

@article{yang2025qwen3,
  title={Qwen3 technical report},
  author={Yang, An and Li, Anfeng and Yang, Baosong and Zhang, Beichen and Hui, Binyuan and Zheng, Bo and Yu, Bowen and Gao, Chang and Huang, Chengen and Lv, Chenxu and others},
  journal={arXiv preprint arXiv:2505.09388},
  year={2025}
}

@misc{qwen3.6-27b,
    title = {{Qwen3.6-27B}: Flagship-Level Coding in a {27B} Dense Model},
    author = {{Qwen Team}},
    year = {2026},
    month = {April},
    url = {https://qwen.ai/blog?id=qwen3.6-27b}
}

@misc{qwen3.6-35b-a3b,
    title = {{Qwen3.6-35B-A3B}: Agentic Coding Power, Now Open to All},
    author = {{Qwen Team}},
    year = {2026},
    month = {April},
    url = {https://qwen.ai/blog?id=qwen3.6-35b-a3b}
}

@misc{qwen3.5,
    title  = {{Qwen3.5}: Towards Native Multimodal Agents},
    author = {{Qwen Team}},
    year   = {2026},
    month  = {February},
    url    = {https://qwen.ai/blog?id=qwen3.5}
}

@article{gemma4release,
  title={Gemma 4 technical report},
  author={{Gemma Team} and Abd, Sherif El and Aggarwal, Vaibhav and Algayres, Robin and Andreev, Alek and Bachem, Olivier and Ballantyne, Ian and Brick, Cormac and C{\u{a}}rbune, Victor and Casbon, Michelle and others},
  journal={arXiv preprint arXiv:2607.02770},
  year={2026}
}

@misc{mistralsmall32,
  title={{Mistral Small 3.2 24B Instruct (2506)}},
  author={{Mistral AI}},
  year={2025},
  howpublished={\url{https://huggingface.co/mistralai/Mistral-Small-3.2-24B-Instruct-2506}},
  note={Model card and weights}
}

@misc{gptoss2025,
      title={gpt-oss-120b \& gpt-oss-20b Model Card},
      author={OpenAI},
      year={2025},
      eprint={2508.10925},
      archivePrefix={arXiv},
      primaryClass={cs.CL},
      url={https://arxiv.org/abs/2508.10925}, 
}

@misc{deepseekv4flash,
      title={DeepSeek-V4: Towards Highly Efficient Million-Token Context Intelligence}, 
      author={{DeepSeek-AI} and Anyi Xu and Bangcai Lin and Bing Xue and Bingxuan Wang and Bingzheng Xu and Bochao Wu and Bowei Zhang and Chaofan Lin and Chen Dong and others},
      year={2026},
      eprint={2606.19348},
      archivePrefix={arXiv},
      primaryClass={cs.CL},
      url={https://arxiv.org/abs/2606.19348}, 
}

@misc{wood2014ethereum,
  author = {Wood, Gavin},
  title = {Ethereum: A Secure Decentralised Generalised Transaction Ledger},
  year = {2014},
  note = {Yellow paper},
  howpublished = {\url{https://ethereum.github.io/yellowpaper/paper.pdf}},
}

@misc{adams2020uniswap,
  author = {Adams, Hayden and Zinsmeister, Noah and Robinson, Dan},
  title = {Uniswap v2 Core},
  year = {2020},
  note = {Whitepaper},
  howpublished = {\url{https://app.uniswap.org/whitepaper.pdf}},
}

@misc{adams2021uniswap,
  author = {Adams, Hayden and Zinsmeister, Noah and Salem, Moody and Keefer, River and Robinson, Dan},
  title = {Uniswap v3 Core},
  year = {2021},
  note = {Whitepaper},
  howpublished = {\url{https://app.uniswap.org/whitepaper-v3.pdf}},
}

@misc{aave2020whitepaper,
  author = {{Aave}},
  title = {Aave Protocol Whitepaper V1.0},
  year = {2020},
  howpublished = {\url{https://github.com/aave/aave-protocol/blob/master/docs/Aave_Protocol_Whitepaper_v1_0.pdf}},
}

@misc{lauko2021liquity,
  author = {Lauko, Robert and Pardoe, Richard},
  title = {Liquity: Decentralized Borrowing Protocol},
  year = {2021},
  howpublished = {\url{https://github.com/liquity/liquity}},
  note = {Whitepaper, rev.\ 0.3},
}

@misc{lido2020staking,
  author = {{Lido}},
  title = {Lido: Ethereum Liquid Staking},
  year = {2020},
  howpublished = {\url{https://lido.fi/static/Lido:Ethereum-Liquid-Staking.pdf}},
}

@misc{rugendyke2020rocketpool,
  author = {Rugendyke, David},
  title = {Rocket Pool White Paper},
  year = {2020},
  note = {Version 2.5.1},
  howpublished = {\url{https://github.com/rocket-pool/rocketpool}},
}

@misc{santoro2022erc4626,
  author = {Santoro, Joey and {t11s} and Jadeja, Jet and Cuesta Ca{\~n}ada, Alberto and {Se{\~n}or Doggo}},
  title = {ERC-4626: Tokenized Vaults},
  year = {2022},
  note = {Ethereum Improvement Proposals, no.\ 4626},
  howpublished = {\url{https://eips.ethereum.org/EIPS/eip-4626}},
}

@misc{foundry2021,
  author = {{Foundry}},
  title = {Foundry: A Blazing Fast, Portable and Modular Toolkit for Ethereum Application Development},
  year = {2021},
  howpublished = {\url{https://github.com/foundry-rs/foundry}},
}

@article{schar2021defi,
  author = {Sch{\"a}r, Fabian},
  title = {Decentralized Finance: On Blockchain- and Smart Contract-Based Financial Markets},
  journal = {Federal Reserve Bank of St.\ Louis Review},
  volume = {103},
  number = {2},
  pages = {153--174},
  year = {2021},
  doi = {10.20955/r.103.153-74},
}

\clearpage
\appendix
\section{The \textsc{IntentIR} DSL}
\label{app:ir}

\textsc{IntentIR} is a small declarative domain-specific language (DSL) with a closed vocabulary, a machine-checked grammar, and static validation before planning.

\paragraph{Grammar.}
The three record types are
\begin{center}\small
\begin{tabular}{@{}l@{\ }l@{}}
\texttt{IntentIR} & $(\textit{user\_goal},\textit{chain},\textit{actions},\textit{constraints},$\\
                  & $\textit{entities},\textit{assumptions},\textit{clarifications},\textit{confidence})$\\[2pt]
\texttt{ActionIR} & $(\textit{type},\textit{protocol},\textit{args})$\\[2pt]
\texttt{ConstraintIR} & $(\textit{type},\textit{params},\textit{priority})$\\
\end{tabular}
\end{center}
Here \textit{type} comes from a closed list of actions, \textit{args} maps field names to parsed values, $\textit{priority}\in\{\textit{required},\textit{preferred},\textit{optional}\}$, and \textit{chain} identifies the target network.
We enforce this grammar using guided JSON decoding \citep{willard2023outlines,dong2025xgrammar}.
For each request, we restrict allowed actions to relevant supported entries, preventing unsupported outputs.

\paragraph{Validation and explicit incompleteness.}
Before planning, static checks normalize argument names and priorities against the registry and verify required fields.
Missing arguments do not cause a parse failure.
Instead, the validator records a $\texttt{ClarificationRequest}(\textit{field},\textit{reason},\textit{suggestions})$ inside the intent, making \textsc{Clarify} a normal output.

\section{RIVET Construction and Corpus Details}
\label{app:benchmark}

\paragraph{Mining, decoding, and replay.}
We collect candidate Ethereum transactions from public BigQuery tables with protocol filters and decode their calldata into typed steps across all eight protocol families.
Token decimals for less common assets come from a curated lookup table.
A Foundry/Anvil adapter \citep{foundry2021} forks Ethereum one block earlier and replays each episode's original calldata in order before applying the 200-episode cap per action.
Multi-step composites come from wallets using multiple protocols within five blocks, grouped into 44 recurring patterns and deduplicated by transaction hash.

\paragraph{Corpus audit.}
Before final evaluation, an audit found 80 episodes whose labels or replay conditions did not match on-chain execution.
We replaced 21 of them with replay-verified real episodes of the same type and corrected the other 59 in place.
Every modified episode passed replay verification again on pinned forks, so all 4{,}300 episodes replay cleanly.
Requests for the 77 episodes whose meaning changed were rewritten under the same rules.

\paragraph{Natural-language generation and state snapshots.}
Anthropic's Claude Sonnet 5\footnote{\url{https://anthropic.com/news/claude-sonnet-5}} writes each request from the decoded transaction fields alone, without seeing other phrasing styles of the same episode, to avoid copying templates.
An automated checker verifies that formal and casual requests include the exact amounts, addresses, and token symbols, while goal-oriented requests leave them out.
Extra checks filter out repeated sentence patterns, and a second model reviews each request to ensure the intended action stays accurate.
Pinned snapshots supply balances, open positions, prices, pool ticks, and vault rates only to the grounder.

\begin{figure*}[t]
\centering
\includegraphics{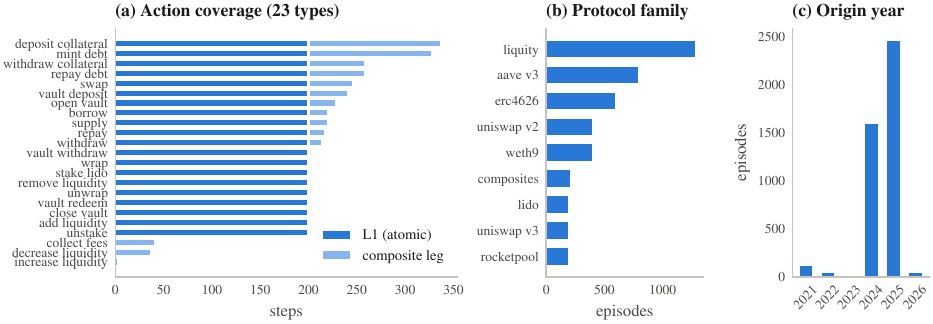}
\caption{\small \textsc{Rivet} composition.
(a)~Steps per action type, split into L1 episodes and composite steps.
(b)~Episodes per protocol family.
(c)~Origin year of the underlying mainnet transaction.}
\label{fig:corpus}
\end{figure*}

\paragraph{Corpus composition.}
Figure~\ref{fig:corpus} shows action counts, protocol families, and transaction years across \textsc{Rivet}.
Twenty actions have 200 single-action L1 episodes each, while \texttt{collect\_fees}, \texttt{decrease\_liquidity}, and \texttt{increase\_liquidity} appear only inside composites.
The three largest composite patterns are deposit-collateral$\to$mint-debt with 66 episodes, swap$\to$vault-deposit with 41, and decrease-liquidity$\to$collect-fees with 28.

\section{Baseline Setup and Fairness}
\label{app:baselines}

\paragraph{Shared setup.}
All baselines use constrained JSON decoding with thinking modes turned off.
They receive the same closed action list, field names, abstention credit, one worked example, and oracle data as VIC-HTN's grounder: token tables, protocol addresses, swap quotes, and pinned balances and positions.
Output length is capped at 512 tokens for Direct and 2{,}048 tokens for CoT, ReAct, and GPT-OSS-120B \citep{gptoss2025} Direct, which outputs intermediate text before JSON.
The scorer accepts either readable token symbols and decimal amounts or raw addresses and base units, so baselines are never penalized for formatting.

\paragraph{Baseline variants.}
\emph{Direct} makes one structured JSON call.
\emph{CoT} \citep{wei2022cot} first writes free-form reasoning and then produces JSON, so formatting rules do not block reasoning.
\emph{ReAct} \citep{yao2023react} queries six lookup tools covering tokens, decimals, protocols, balances, quotes, and positions for up to six turns before outputting the final calls.

\section{Neural Parser Ablations and Rules}
\label{app:neuro}

\begin{table}[t]
\centering
\footnotesize
\setlength{\tabcolsep}{2.7pt}
\begin{tabular}{@{}lcccccc@{}}
\toprule
 & \multicolumn{3}{c}{$\Delta$tx-args} & \multicolumn{3}{c}{$\Delta$action match} \\
\cmidrule(lr){2-4}\cmidrule(lr){5-7}
Parser variant & 8B & 27B & 35B & 8B & 27B & 35B \\
\midrule
Monolithic & $-38.3$\rlap{$^{*}$} & $-26.1$\rlap{$^{*}$} & $-33.3$\rlap{$^{*}$} & $-23.8$ & $-24.3$ & $-30.4$ \\
Decomp., no EEL & $-14.8$\rlap{$^{*}$} & $-15.1$\rlap{$^{*}$} & $-12.2$\rlap{$^{*}$} & $-0.1$ & $+0.1$ & $+0.3$ \\
No LLM (lexical) & $-52.1$\rlap{$^{*}$} & $-62.4$\rlap{$^{*}$} & $-59.2$\rlap{$^{*}$} & $-55.2$ & $-68.1$ & $-64.2$ \\
\bottomrule
\end{tabular}
\caption{\small \textbf{Neural-side ablations with the envelope fixed.}
Entries show percentage-point drops relative to the full decomposed parser on the evaluation split.
Decomposition drives \emph{action selection}, while EEL drives \emph{argument binding}.}
\label{tab:neuro}
\end{table}

Table~\ref{tab:neuro} gives the per-model ablation results behind Figure~\ref{fig:neuro}.
On multi-step composites, single-call monolithic parsing loses $47.1$, $29.3$, and $36.0$pp on tx-args match for 8B, 27B, and 35B.
Removing EEL loses $7.8$, $17.3$, and $16.8$pp, showing that larger models mainly struggle with argument binding on composites.
Replacing the LLM with a rule-based parser drops composite accuracy to $29.8\%$, which is $45.9$ to $65.2$pp below the three neural parsers.

\paragraph{Deterministic post-parse rules.}
Two deterministic rules handle edge cases after parsing.
First, when a request repeats the same action type, such as two collateral deposits, an ordering rule maps each step to the extracted numbers and identifiers in request order so separate steps do not collapse into one.
Second, if a grounded plan defaults a missing amount to spending the user's full balance, the pipeline turns it into a clarification question.
This conversion is skipped only when the request names a number, uses a word like ``all'' or ``entire'', or exits a unique position.
Genuine safety failures still remain refusals.

\section{Evaluation Metrics and Scoring Details}
\label{app:metrics}

\paragraph{Scoring conventions.}
The 11{,}576-variant evaluation split and the 12{,}862-variant full gradeable set agree within $0.3$pp across all shared cells.
Of 12{,}900 variants in \textsc{Rivet}, 38 argument-free or goal-only rows are excluded, while all parsing, planning, and grounding failures score zero.
Tx-args match compares emitted calls with ground-truth steps in order after ignoring token approvals and slippage bounds.
Any plan with a refused step counts as emitting no transaction.
Paired significance tests use exact McNemar tests and 10{,}000-sample bootstrap confidence intervals.

\paragraph{Why tx-args match can exceed action match.}
In Table~\ref{tab:main}, tx-args match is higher than action match for two reasons.
First, goal-oriented requests earn credit for asking about missing amounts even if the parsed action label differs, and these rows are excluded from the formal+casual row.
Second, equivalent action labels can still compile to the exact same on-chain function selector and arguments.

\section{Guardian Replay Outside Scoring}
\label{app:guardian}

\begin{table}[t]
\centering
\footnotesize
\setlength{\tabcolsep}{4pt}
\begin{tabular}{@{}llcc@{}}
\toprule
Parser & Level & \makecell{Wrong-args\\blocked} & \makecell{Exec-gap\\(correct)} \\
\midrule
Qwen3-8B      & L1    & $49.2\%$ & $0.0\%$ \\
              & L2/L3 & $29.6\%$ & $0.8\%$ \\
Qwen3.6-27B   & L1    & $44.4\%$ & $0.0\%$ \\
              & L2/L3 & $44.3\%$ & $0.0\%$ \\
\bottomrule
\end{tabular}
\caption{\small \textbf{Fork replay results for the runtime guardian.}
\emph{Wrong-args blocked} is the percentage of wrong-argument transactions caught by the guardian on replay.
\emph{Exec-gap} is the percentage of transactions with correct arguments that still revert on chain.}
\label{tab:guardian}
\end{table}

Table~\ref{tab:guardian} replays each parser's emitted transactions on pinned forks outside the scored pipeline, counting a call as blocked only when its revert reproduces on re-simulation.
An \emph{exec-gap} happens when a call has the right scored arguments yet still reverts on chain.
Exec-gaps are rare: $0.0\%$ on L1 for both 8B and 27B, and $0.8\%$ for 8B and $0.0\%$ for 27B on composites.
On L1, $56\%$ of wrong-argument calls from Qwen3.6-27B \citep{qwen3.6-27b} still succeed on replay because they pass wrong values that nonetheless satisfy on-chain checks.
Because planning already inserts ERC-20 approval resets when needed, runtime approval repair triggers zero automatic fixes.

\section{Paired Worlds for the Refusal Test}
\label{app:refusal}

The refusal test starts from 397 cached parses across eight action families with on-chain preconditions, taking up to 50 eligible episodes per family and 47 for debt repayment.
We exclude one native-ETH staking pair because zeroing ERC-20 balances left native ETH untouched, leaving 396 valid pairs.
Each request runs under both an infeasible chain state, such as a zero token balance, and its feasible control, with the full request text provided just as in real use.
In this setting, the missing-amount clarification rule turns 45 and 44 feasible controls of the two planners into clarifications after grounding, while zero are refused at planning.

\end{document}